\documentclass{article}

\usepackage[preprint]{neurips_2026}

\usepackage[utf8]{inputenc} 
\usepackage[T1]{fontenc}    
\usepackage{hyperref}       
\usepackage{url}            
\usepackage{booktabs}       
\usepackage{amsfonts}       
\usepackage{nicefrac}       
\usepackage{microtype}      
\usepackage{xcolor}         

\usepackage{graphicx}
\usepackage{subfigure}
\usepackage{makecell}
\usepackage{algorithm,algorithmic}
\usepackage{paralist,amsmath, amssymb,bm}
\usepackage{multirow}
\usepackage{ntheorem}
\newtheorem{thm}{Theorem}
\newtheorem*{theorem*}{Theorem}

\newtheorem*{proof}{Proof}

\usepackage{enumitem}
\usepackage{textcase}
\usepackage{booktabs}
\usepackage{fancybox}
\usepackage{wrapfig,lipsum}
\usepackage[normalem]{ulem}
\usepackage[table]{xcolor} 

\usepackage{amsopn}
\usepackage{subcaption}

\usepackage{titlesec}

\titlespacing*{\section}
  {0pt}        
  {6pt}        
  {3pt}        

\titlespacing*{\subsection}
  {0pt}        
  {4pt}        
  {2pt}        

\def\cB{\mathcal{B}}
\def\cD{\mathcal{D}}

\def\cM{\mathcal{M}}

\def\cT{\mathcal{T}}

\def\E{\mathbb E}

\def\T{\mathbb T}

\def\I{\mathbb I}

\def\w {\mathbf{w}}

\def\x{\mathbf{x}}

\def\y{\mathbf{y}}

\title{From Non-Reasoning to Reasoning: Task-Aware Self-Replay for Continual Learning of LLMs
}

\author{%
  Gang Li$^1$\quad\quad Yuwen Tan$^2$ \quad\quad Ming Lin\quad\quad  Boqing Gong$^2$\quad\quad Tianbao Yang$^1$ \\
  $^1$ Texas A\&M University\\
  $^2$ Boston University\\
  \texttt{gang-li@tamu.edu, yuwentan@bu.edu, linming04@gmail.com} \\
  \texttt{  bgong@bu.edu, tianbao-yang@tamu.edu} 
}

\begin{document}

\maketitle

\begin{abstract}
Recent advances of large language models (LLMs) capable of structured, deliberative reasoning mark a pivotal step toward human-level intelligence. Yet fine-tuning LLMs to cultivate this reasoning ability induces significant distributional shift, causing catastrophic forgetting of previously acquired capabilities, particularly on non-reasoning tasks such as instruction following and safety alignment. While catastrophic forgetting has been widely studied in continual learning (CL) for traditional classification models, existing CL methods transfer poorly to the LLM setting due to two fundamental challenges: (i) LLMs operate enormous output spaces of language generation, and (ii) LLMs are evaluated across diverse tasks with heterogeneous criteria. Consequently, standard memory replay, which revisits a single reference output for each input, fails to capture the rich behavioral distributions that must be preserved.
To address this challenge, we propose {\bf Task-Aware Self-Replay (TASR)}, a principled CL framework in which the original model generates diverse replay responses conditioned on prior task inputs, directly approximating the full behavioral distribution rather than collapsing it to a single target output. This design is grounded in a theoretical analysis showing that performance degradation on any prior task, measured by any bounded reward function, is upper-bounded by the KL divergence between the original and updated model distributions conditioned on that task's input data. Motivated by this insight, we formulate fine-tuning as a constrained optimization problem, where the reasoning objective drives adaptation and per-task KL divergence constraints enforce retention of prior capabilities.  Empirically, across eight baselines, TASR achieves a substantially better adaptation-retention tradeoff, significantly improving reasoning performance while preserving instruction following, safety, and other pretrain-aligned behaviors.

\end{abstract}

\section{Introduction}
Recent advances in large language models (LLMs) mark a shift from 
fast, heuristic-driven (``System 1'') behavior to more structured, 
deliberative (``System 2'') reasoning~\cite{li2025system}. Open-source 
reasoning models, most notably DeepSeek-R1~\cite{guo2025deepseek} 
and its variants, have demonstrated that this transition can be 
achieved through fine-tuning on reasoning-intensive data consisting 
of long chains of thought with self-reflection and verification steps. 
However, such reasoning data is fundamentally different in structure 
and style from the fine-tuning data used to cultivate non-reasoning 
capabilities such as instruction following, safety alignment, and 
conversational fluency. This distributional gap drives the model away 
from the non-reasoning data distribution, causing it to catastrophically forget previously acquired capabilities. This forgetting phenomenon has been confirmed by 
both industry reports~\cite{openo1} and academic 
studies~\cite{huan2025does}, and represents a fundamental obstacle 
to deploying reasoning-capable LLMs in practice.

This tension between acquiring reasoning capabilities and retaining non-reasoning ones is the central concern of continual learning (CL). 
However, despite a rich CL literature developed for conventional machine 
learning models~\cite{zheng2025towards}, existing methods transfer poorly to the LLM setting due to two fundamental differences. 
First, conventional models produce outputs from a small, fixed label 
set, whereas LLMs generate from an effectively unbounded token space, 
making it far harder to characterize or protect prior knowledge. 
Second, LLM capabilities span a heterogeneous collection of tasks (e.g.,
instruction following, common-sense reasoning, safety, and more), each 
evaluated by different criteria, unlike classification where a single 
metric suffices. 

Memory replay~\cite{scialom2022fine,rolnick2019experience,buzzega2020dark,
nikoloutsopoulos2024kullback} revisits stored input-output pairs from 
prior tasks, but its core assumption that each input has a single 
``golden'' reference output is fundamentally mismatched with the 
LLM setting. Unlike classification, where one correct label exists 
per input, LLM tasks such as instruction following admit a vast space 
of valid and diverse responses. Pinning the model to a single 
reference output not only fails to capture this richness, but actively 
penalizes the model for producing equally valid alternatives, making 
it a poor proxy for preserving the full behavioral distribution of 
prior tasks.   Moreover,  open-weight LLMs such  as DeepSeek~\cite{guo2025deepseek} and Qwen~\cite{2025arXiv250509388Y} do not disclose their fine-tuning  data, making it impossible to directly replay 
the data that shaped their non-reasoning capabilities.  This limitation has motivated a line of memory-free CL  methods, including parameter 
regularization~\cite{kumar2023maintaining,kirkpatrick2017overcoming}, 
subspace learning~\cite{biderman2024lora,panda2024lottery,chen2024mofo}, 
and sample reweighting~\cite{sanyal2025upweighting,lin2025sft}, that 
sidestep the data availability problem by constraining how model 
parameters evolve during fine-tuning. However, this comes at a steep 
cost: by limiting the degree to which the model can change, these 
methods lack the flexibility to accommodate the large distributional 
shifts that reasoning fine-tuning demands, leaving them caught in an 
inherent adaptation-retention dilemma.

We argue that an effective solution must simultaneously resolve both 
sides of this tension: it must allow sufficient behavioral change to 
support the emergence of strong reasoning, while precisely protecting 
the capabilities the model already has. To this end, we propose \textbf{Task-Aware Self-Replay (TASR)}, a CL framework  in which the original model generates diverse replay targets 
conditioned on prior task inputs, directly approximating the full  behavioral distribution rather than collapsing it to a single  reference output. This self-generated replay requires no access to the original training data, sidestepping the data availability 
bottleneck, while more faithfully approximating the full behavioral 
distribution of each prior task than any single reference output 
could.  

The proposed TASR framework is grounded in a  theoretical result we derive 
showing that degradation on any prior task under any bounded 
reward is controlled by the KL divergence between the old and updated model distributions conditioned on that task's 
input data. This naturally motivates a constrained optimization 
formulation in which the reasoning fine-tuning objective is optimized subject to per-task empirical KL divergence constraints, providing explicit and 
interpretable control over forgetting. Extensive experiments against 
eight competitive baselines demonstrate that TASR strikes a 
substantially better balance between reasoning gains and general capability 
retention.

Our main contributions are as follows:
\begin{itemize}[leftmargin=*, itemsep=-0.6pt]
    \item We establish a theoretical bound showing that forgetting on any prior task, measured under any bounded reward function, is controlled by 
    the task-specific KL divergence between the output distributions of the original and updated models conditioned on that 
    task's input data, providing a rigorous foundation for designing 
    task-aware fine-tuning objectives.
    \item We propose TASR, which leverages the original model as a 
    self-replay generator to approximate the full behavioral 
    distribution of prior tasks without requiring access to original 
    fine-tuning data, and formulates continual fine-tuning  of reasoning models as a 
    KL-divergence constrained optimization problem with explicit per-task retention guarantees.
   \item We evaluate TASR for continual learning of instruct models for reasoning tasks against eight competitive baselines across 
    a suite of reasoning and non-reasoning benchmarks, demonstrating 
    that TASR achieves a substantially better adaptation-retention 
    tradeoff, with strong reasoning gains and minimal degradation on 
    instruction following, safety, and other instruct-aligned 
    capabilities.
\end{itemize}
\setlength{\textfloatsep}{4pt}

\section{Related Work}
Our work is closely related to continual learning, which studies how to train models on new tasks while mitigating catastrophic forgetting~\cite{mccloskey1989catastrophic}. To better align and understand our proposed method, we categorized prior works into three settings by their reliance on data from previous tasks: memory-based methods, memory-free methods, and synthetic-data methods. For a broader overview of this area, we refer readers to recent surveys~\cite{wang2024comprehensive,zheng2025towards}.


\textbf{Memory-Based Methods.}
Memory-based approaches assume access to a subset of data from previous tasks during training.  Based on how they
make use of old data, these methods include (a) replay-based methods~\cite{bang2021rainbow,ren2024analyzing,tiwari2022gcr,rolnick2019experience,aljundi2019gradient,robins1995catastrophic,ratcliff1990connectionist}, which explicitly store a subset of past data in a memory buffer and interleave it with current task data during training to refresh the model’s memory;   
(b) distillation-based methods~\cite{buzzega2020dark,rebuffi2017icarl,ke2021classic,hou2019learning,douillard2020podnet,castro2018end}, which transfer knowledge by minimizing a divergence between logits (or intermediate representations) of stored old samples produced by the new and the old models;
(c) gradient-based methods~\cite{lee2021sequential,wang2021training,farajtabar2020orthogonal,lopez2017gradient,chaudhry2018efficient}, which use gradients computed on stored past data to prevent forgetting by ensuring that updates on new tasks do not increase loss on previous tasks. These approaches have also been adapted to  LLM finetuning~\cite{scialom2022fine,mi2020continual,wang2024inscl,xiong2023rationale,mok2023large, madotto2021continual, wang2023orthogonal}. While these methods achieve strong performance by revisiting a subset of past data, their applicability to LLMs is limited, as the stored output data is not rich enough to capture the model's behavior.

\textbf{Memory-Free Methods.}
Due to the limited availability of pretraining data in LLM continual learning, memory-free methods have received increasing attention. These approaches avoid past data, instead preserving prior knowledge by constraining updates through parameterization
or optimization dynamics. Previous work \cite{biderman2024lora, panda2024lottery, chen2024mofo} shows that restricting weight updates to a low-rank subspace or selectively updating subsets of parameters can effectively mitigate catastrophic forgetting.
Model averaging~\cite{wortsman2022robust,ilharco2022editing,kleiman2025soup,lin2024mitigating} combines pre-trained and fine-tuned parameters via convex combinations to balance adaptation and retention.
In addition, \cite{qin2023lifelong,Zhang2022ContinualSG,Geng2021ContinualLF,Zhao2024SAPTAS} dynamically grows the network for new tasks or allocates separate parameters per task. Methods such as FLOW~\cite{sanyal2025upweighting}, TALR~\cite{lin2025sft}, and STM~\cite{wu2025mitigating} explore reweighting and masking mechanisms to mitigate forgetting by dynamically adjusting the contribution of easy and hard samples, or tokens. L2 regularization on model weights~\cite{kumar2023maintaining,kirkpatrick2017overcoming} and KL-divergence regularization on new task data~\cite{shenfeld2025rl,yangmemory} are also explored to constrain model drift. While memory-free methods are simple to adopt, they often yield inferior performance due to limited learning flexibility or the lack of explicit past information, which hinders their ability to effectively retain previously acquired knowledge. 

\textbf{Synthetic-Data Methods.} 
In the context of fine-tuning LLMs, leveraging synthetic data has emerged as an effective strategy to improve and adapt large language models. Instead of storing past data, synthetic-data methods generate samples that approximate previous distributions and use them to enable continual learning~\cite{Zhao2022PromptCV,Qin2021LFPT5AU, Sun2019LAMOLLM, Maekawa2023GenerativeRI, Huang2024MitigatingCF,Bansal2025ContextFreeSD,Sun2026TalkingTY}. Specifically, LAMOL~\cite{Sun2019LAMOLLM} and HMI-LAMOL~\cite{Maekawa2023GenerativeRI} train the language model to simultaneously learn to solve the tasks and generate training samples. LFPT5~\cite{Qin2021LFPT5AU} jointly optimizes prompt embeddings as a task solver and data generator, incorporating a KL divergence loss to preserve label consistency between previous and current models. When starting from a public LLM checkpoint pretrained externally where pretraining data and recipe are not available, \cite{Huang2024MitigatingCF} prompts the model with a few exemplars to generate examples similar to those seen in the previous tasks and replay them to reduce forgetting.
\cite{Bansal2025ContextFreeSD} utilizes models' "bos\_token" as prompt to generate context-free data, allowing for an approximated estimation of KL divergence between the trained model and starting model.  \cite{Sun2026TalkingTY} and ~\cite{ding2025improved} use pre-defined chat templates to generate instructions first and then responses, which are mixed with new domain-specific data to mitigate forgetting. Our method is different in the sense that task-aware self-replay is more closely aligned with prior tasks, making it more effective at preserving those capabilities.


The use of self-generated responses of the base model for mitigating capability forgetting has been considered in~\cite{lu2025onpolicydistillation}. However, our work differs in two key aspects: (i) we provide a theoretical justification for incorporating these responses through task-specific KL divergence constraints; (ii) we formulate continual fine-tuning as a constrained learning problem with per-task KL divergence constraints, which is more principled than their data-mixing approach.  Self-distillation has also been studied in ~\cite{shenfeld2026self} to enable continual learning. The key distinction lies in that they leverage responses generated by the new model conditioned on prompts from the current task for learning, whereas our approach uses responses from the initial model conditioned on prompts from prior tasks to support retention.

\textbf{Constrained Learning.}  Constrained optimization has been explored for continual  learning~\cite{li2024retention,yang2026singleloop}, and our 
optimization technique builds on similar foundations. However, our 
work differs in both scope and formulation: we specifically address 
continual learning of LLMs and introduce a novel per-task KL 
divergence constraint designed to mitigate catastrophic forgetting 
of non-reasoning capabilities during reasoning fine-tuning.

\section{Analysis of Performance Change on Prior Tasks}

\textbf{Notations.} Our problem is to elicit reasoning capabilities from a well-pretrained non-reasoning model, while preserving its existing capabilities. Let  $\pi_{\theta}(\y|\x)$ denote an LLM with $\theta$ being the model parameter, where the response $\y$ is generated conditioned on the prompt $\x$. The pretrained non-reasoning model has undergone multiple rounds of training and acquired proficiency across a set of tasks $\T = \{\cT_1, \cT_2, \ldots, \cT_m\}$, such as the instruction-following task, commonsense reasoning task, safety tasks, etc. We conduct continual learning to induce its reasoning capabilities and transform it into a more comprehensive model. Let $\pi_{0}$ denote the base pretrained model. The model for a new task is initialized from $\pi_{0}$. When learning a new task $\cT_{\text{new}}$, the goal is not only to improve the capability for task $\cT_{\text{new}}$ but also to preserve the knowledge from former tasks $\{\cT_1, \ldots, \cT_{m}\}$.


Suppose the capability of a model on task $\cT_k$ is measured by using a reward function $f_k(\cdot, \cdot)$, as defined by 
\begin{align}
    M_k(\pi) = \E_{\x\sim \mathfrak D_{k}}\E_{\y\sim\pi(\cdot|\x)}f_k(\x,\y),
\end{align}
where data distribution $\mathfrak{D}_k$ is associated with task $\cT_k$.
For task $\cT_k$, we define the KL divergence between induced distributions of the updated model $\pi_\theta$ and the original model $\pi_{0}$ as $$G_k(\pi_0, \pi_\theta)=\E_{\x\sim\mathfrak{D}_k}{\text{KL}}(\pi_{0}(\cdot|\x), \pi_{\theta}(\cdot|\x)) = \E_{\x\sim\mathfrak{D}_k}\E_{\y\sim\pi_0(\cdot|\x)}\log\frac{\pi_{0}(\y|\x)}{\pi_\theta(\y|\x)},$$ and its empirical estimator is given by
\begin{align}
    \widehat {G}_k(\theta)  = \frac{1}{|\cD_k|}\sum_{\x \in \cD_k}\frac{1}{|S_\x|}\sum_{\y'\in S_{\x}}\log\frac{\pi_{0}(\y^\prime|\x)}{\pi_\theta(\y^\prime|\x)},
\end{align}
 where $\cD_k$ is a set of input data sampled from $\mathfrak{D}_k$, and $S_{\x}= \{\y_j^\prime\} \sim\pi_{0}(\cdot|\x)$ is a set of responses sampled from $\pi_0(\cdot|\x)$.

\subsection{Performance Change Bound of Prior Tasks}
A fundamental question in continual learning of LLMs is how to quantify the performance change on any prior tasks. To this end, we bound the performance gap between any two models, under bounded reward functions.



\begin{thm} \label{thm:kl}
For a task $\cT_k$, suppose the reward function is bounded $|f_k(\cdot, \cdot)|\leq B$. The performance difference between any model $\pi_\theta$ and the original model $\pi_{0}$ is bounded by the  KL divergence between them as measured on data from $\mathfrak{D}_k$, i.e., 
\begin{align*}
    |M_k(\pi_{\theta}) - M_k(\pi_{0})|^2 \leq 2B^2 G_k(\pi_{0}, \pi_{\theta}).
\end{align*}
\end{thm}

 This theorem indicates that the potential model performance degradation on a given task $k$ is bounded by the KL divergence between the original and updated model distributions on task $k$. This provides a tangential approach to estimate the potential performance degradation on prior tasks in CL.  In practice, we only have access to  empirical data $\cD_k \sim \mathfrak{D}_k$ for task $k$ and compute the empirical KL divergence $\widehat G_k(\theta)$.  The following theorem provides a bound of performance change based on $\widehat G_k(\theta)$. 
\begin{thm}[Performance Change Bound by Finite-Sample KL Divergence]  \label{thm:emp_kl}
 For task $\cT_k$, a set of examples $\cD_k=\{\x_i\}_{i=1}^{n_k}$ are drawn from $\mathfrak{D}_k$. Suppose that for $\y\sim\pi_0(\cdot|\x)$, $|\log\frac{\pi_{0}(\y|\x)}{\pi_{\theta}(\y|\x)}|\leq C$. With probability at least $1-\delta$, the performance difference between the new model $\pi_\theta$ and the old model $\pi_{0}$ is bounded by 
\begin{align*}
    |M_k(\pi_{\theta}) - M_k(\pi_{0})|^2 \leq 2B^2 \left( \widehat {G}_k(\theta)+C\sqrt{\frac{2\log(4/\delta)}{n_k}}+C\sqrt{\frac{2\log(4n_k/\delta)}{|S_\x|}}\right),
\end{align*}
where $\widehat {G}_k(\theta)$ is the empirical KL divergence estimator for task $k$, and $S_{\x}= \{\y_j^\prime\} \sim\pi_{0}(\cdot|\x)$ is a set of responses sampled from $\pi_0(\cdot|\x)$ for KL divergence approximation.
\end{thm}

\textbf{Remark.} This theorem implies that minimizing the empirical KL divergence estimator for task $k$ reduces the upper bound on performance degradation. In addition, larger sample sizes, both in terms of task data ($n_k$) and sampled responses ($|S_{\x}|$), lead to smaller statistical estimation error. The proof is provided in Section~\ref{prf:thm2} in the appendix.

\section{Task-Aware Self-Replay (TASR) for Continual Learning}

We consider continually developing the LLM to improve it for a target task $\cT_{\text{new}}$ (e.g., mathematical reasoning), which is associated with a data distribution $\mathfrak{D}$. 
In practice, a set of training data related to the target task $\cT_{\text{new}}$ is collected for training, denoted by $\cD = \{(\x_i, \y_i)\}_{i=1}^{n_o}$, where $\x_i$ is the input prompt and $\y_i$ is the reference output. 

\subsection{Task-Aware Self-Replay (TASR)}


Inspired by our theoretical analysis, we formulate continual fine-tuning LLMs as a constrained learning problem with per-task KL divergence constraints, which provides explicit and interpretable control over forgetting:
\begin{equation}\label{eqn:llm_emp}
\begin{aligned}
    &\min_{\theta} F(\theta, \cD):=\frac{1}{|\cD|}\sum_{(\x, \y) \in \cD}\mathcal{L}(\x, \y, \pi_\theta) \\
    & s.t. \quad    \widehat {G}_k(\theta):  = \frac{1}{|\cD_k|}\sum_{\x \in \cD_k}\frac{1}{|S_\x|}\sum_{\y'\in S_{\x}}\log\frac{\pi_{0}(\y^\prime|\x)}{\pi_\theta(\y^\prime|\x)}\leq 0, \quad k=1,2,\ldots, m,
\end{aligned}
\end{equation}
where $\mathcal{L}(\x, \y, \pi_\theta)$ is a loss function for the target task.  In this paper, we consider SFT loss function: 
\begin{align}
\mathcal{L}(\x, \y, \pi_\theta) = -\frac{1}{|\y|}\sum_{t=1}^{|\y|}\log \pi_\theta(\y_t|\x,\y_{<t}).
\end{align}
Note that in Eqn.~\eqref{eqn:llm_emp}, the outputs $\y'$ in each  KL divergence constraints $\widehat G_k\leq 0$ is sampled from the old model $\pi_0(\cdot|\x)$ conditioned on the input $\x$. This greatly simplifies data collection for prior tasks, as only the prompts are required, without any annotations for reference outputs. Moreover, for each prompt $\x$, we can generate arbitrarily many responses $\y^\prime$ offline, which helps alleviate overfitting.


\subsection{Optimization}
One remaining question is how to solve the above problem~\eqref{eqn:llm_emp}. Following constrained optimization literature~\cite{yang2026singleloop}, we use the penalty method to solve the optimization problem by converting~\eqref{eqn:llm_emp} into following unconstrained problem:

\begin{equation}\label{eqn:llm_uncons}
\begin{aligned}
 \min_{\theta }  F(\theta, \cD) + \frac{1}{m}\sum\nolimits_{k=1}^m  \beta [\widehat G_k(\theta ) ]_+,
\end{aligned}
\end{equation}
where $[\cdot]_+=\max\{\cdot,0\}$ and $\beta\geq0$ is the penalty parameter. 

The gradient of $\ F(\theta, \cD)$ can be estimated unbiasedly with a mini-batch estimator. However, the subgradient of the penalized term $\partial ([\widehat G_k(\theta ) ]_+) =\I[\widehat G_k(\theta )> 0 ] \nabla \widehat G_k(\theta )$ may suffer from a large approximation error with mini-batch estimators,  due to the non-linear indicator function $\I[\cdot]$. To address this issue, we adopt a moving average estimator $u_k$ for estimating $\I[\widehat G_k(\theta )>0 ]$ following existing works~\cite{li2025retentioncentricframeworkcontinuallearning}, which at the $t$-th iteration is updated by 
\begin{align}\label{eqn:llm_u}
  u_{k}^{t+1}  &= (1-\gamma)u_{k}^{t}+\gamma \widetilde G_k(\theta_t), k=1,\ldots, m,
\end{align}
where $\widetilde G_k(\theta_t)$ is a mini-batch estimator of $\widehat G_k(\theta_t)$ computed by 
  \begin{align*}
\widetilde G_k(\theta_t) &= \frac{1}{|\cB_k|}\sum\nolimits_{(\x, \y') \in \cB_k}\log\frac{\pi_{0}(\y^\prime|\x)}{\pi_{\theta_t}(\y^\prime|\x)},\end{align*}
where $\cB_k=\{(\x, \y')\}$ is a mini-batch of input-output pairs with $\x$ sampled from $\cD_k$ and $\y'$ sampled from $S_{\x}$.   It can be shown that the estimator error of $u_k^t$ progressively reduces to zero,  stabilizing optimization~\cite{li2025retentioncentricframeworkcontinuallearning}. With $u_k^{t+1}$, the gradient of the penalized term at $\w_t$ is approximated by  
\begin{equation}\label{eqn:llm_pen}
\nabla_p = \frac{1}{m}\sum\nolimits_{k=1}^m\beta\I[u_k^{t+1}>0]\nabla \widetilde G_k(\theta_t).
\end{equation}
\begin{algorithm}[t!]
\caption{ Algorithm for solving Eqn.~\eqref{eqn:llm_emp}}
\label{alg:llm}
\begin{algorithmic}[1]
\STATE \textbf{Input:} Initial model $\theta_{0}$, dataset $\cD$ for target task, dataset $\cD_k$ for old tasks, hyperparameters $ \beta, \gamma$.

\STATE For each $k$ and  each $\x\in\cD_k$, sample a set of responses $S_\x$  from $\pi_0(\cdot|\x)$

\FOR{$t=0, 1 ,\cdots, T-1$}
    \STATE{Sample a batch of samples from $\cD$ denoted by $\cB$ 
    }
    \STATE{Compute gradient estimator of $F(\theta_t, \cD)$ by $\widehat \nabla F(\theta_t, \cB)= \frac{1}{|\cB|}\sum_{(\x, \y)\in \cB} \nabla_{\theta_t} \mathcal{L}(\x, \y, \pi_{\theta_t})$
    }
    \FOR{$k=1, 2, \cdots, m$}
        \STATE Sample a batch of prompts from $\mathcal{D}_k$ and construct mini-batch $\mathcal{B}_k={(\x, \y')}$, with $\y' \sim S_{\x}$
        \STATE Update the estimator $u_k^{t+1}$ of 
        $\widehat G_k(\theta_t)$ by Eqn.~\eqref{eqn:llm_u}
    \ENDFOR
    \STATE Compute a gradient estimator $\widehat \nabla F(\theta_t, \cB) +\frac{1}{m}\sum\nolimits_{k=1}^m\beta\I[u_k^{t+1}>0]\nabla \widetilde G_k(\theta_t)$
    \STATE Update $\theta_{t+1}$ by AdamW optimizer
\ENDFOR
\end{algorithmic}
\end{algorithm}
The detailed steps of the algorithm are presented in Algorithm~\ref{alg:llm}. This algorithm is guaranteed to converge to a KKT solution of the original constrained optimization problem under proper conditions~\cite{yang}[Sec. 6.7]. 

\subsection{Compare with Memory-Based Methods}\label{sec:mebm}
Let us compare TASR with two standard memory-based methods for CL. Both methods  utilize prior tasks' data including prompts and their reference responses to maintain previous capabilities. A standard memory replay method is to minimize the following regularized objective: 
\begin{equation}\label{eqn:cl_gold}
\begin{aligned}
    &\min_{\theta } \frac{1}{|\cD|}\sum_{(\x, \y) \in \cD}\mathcal{L}(\x, \y, \pi_\theta) - \beta \frac{1}{m}\sum_{k=1}^m\frac{1}{|\bar\cD_k|}\sum_{(\x, \y) \in \bar\cD_k}\log\pi_{\theta}(\y|\x),
\end{aligned}
\end{equation}
where $\bar\cD_k$ denotes a set of input and reference output pairs for task $k$.

For the second method, we consider an extension of Dark Experience Replay++ (DER++) method~\cite{buzzega2020dark}. Different from the above standard regularized approach, DER++ adds a KL divergence term between the logits produced by the learned model and the old model on the stored data. For traditional classification problem, there is only one logit vector corresponding to all class labels for each data. However, for LLMs each token in the output $\y$ has a logit vector corresponding to all tokens. Hence, the extension of DER++ for LLM can be formulated as:
\begin{align}\label{eqn:der}
    \frac{1}{|\cD|}\sum_{(\x, \y) \in \cD}\mathcal{L}(\x, \y, \pi_\theta) 
    & - \beta \frac{1}{|\cM|}\sum_{(\x, \y) \in \cM}\log \pi_\theta(\y|\x), \\
    & + \alpha \frac{1}{|\cM|}\sum_{(\x, \y) \in \cM}\frac{1}{|\y|}\sum_{t=1}^{|\y|}\text{KL}(\pi_{0}(\cdot|\x,\y_{<t}), \pi_{\theta}(\cdot|\x,\y_{<t}) ),\notag
\end{align}
where $\cM= \bar\cD_1 \cup \bar\cD_2\cup\cdots\cup\bar\cD_m$. Since directly calculating $\text{KL}(\pi_{0}(\cdot|\x,\y_{<t}), \pi_{\theta}(\cdot|\x,\y_{<t})$ leads to substantial computation cost due to the large size of vocabulary (as large as 100k) and long sequence ( as large as 8k). In practice, we can use  the probability corresponding to the token in the reference response to approximate the KL divergence term, replacing the last term above with the following: 
\begin{align}
     \alpha \frac{1}{|\cM|}\sum_{(\x, \y) \in \cM}\frac{1}{|\y|}\sum_{t=1}^{|\y|}\pi_0(\y_{t}|\x,\y_{<t})\log \frac{\pi_0(\y_{t}|\x,\y_{<t})}{\pi_\theta(\y_{t}|\x,\y_{<t})}.
\end{align}
We refer to this approach as aDER++.

Let us discuss the similarities and differences between these methods and TASR. In terms of similarity, the constraint function in TASR $$\widehat G_k(\theta) = - \frac{1}{|\cD_k|}\sum_{\x \in \cD_k}\frac{1}{|S_\x|}\sum_{\y'\in S_{\x}}\log\pi_\theta(\y^\prime|\x) + \text{constant} $$ is similar to the regularized function (the second term) in~(\ref{eqn:cl_gold}) and (\ref{eqn:der}). However, there are two differences. The first key difference is that the above two methods use reference outputs $\y$, while TASR uses the self-generated outputs $\y'$ by the prior model $\pi_0$. In light of the performance change bound in Theorem~\ref{thm:emp_kl}, TASR is more aligned with the goal of retaining the performance of prior tasks.  The second difference lies at the algorithm for handling the constraint function $\widehat G_k(\theta)$. According to the gradient estimator in~(\ref{eqn:llm_pen}), when the estimator $u_k^{t+1}$ is less than zero (indicating the constraint is likely satisfied), then no back-propagation is required on the constraint function, yielding more efficient updates.  


\section{Experiments}

We validate our method on continually improving open-weight LLMs. Specifically, we aim to induce reasoning capability, including mathematical reasoning and coding reasoning, from well-pretrained non-reasoning models while preserving their previously owned capabilities. 

\textbf{Datasets.} For mathematical reasoning, we utilize nvidia/OpenMathReasoning dataset~\cite{moshkov2025aimo2}, which has around 306K unique mathematical problems and 3.2M long chain-of-thought (CoT) solutions. We sample 263k question-answer pairs with responses length less than 8k. For coding reasoning capability, we utilize nvidia/OpenCodeReasoning dataset~\cite{ahmad2025opencodereasoning}, which comprises 28,319 unique programming questions and 735,255 solutions in Python code. We sample 232k question-answer pairs with responses length less than 8k. For prior tasks, we collect a set of samples for memory-based methods and our method. Specifically, we used  (1) 1531 samples from validation set of MMLU~\cite{hendryckstest2021}, (2) 2k examples sampled from the training set of Winogrande~\cite{ai2:winogrande} , (3) 1119 samples from training set of ARC-Challenge~\cite{allenai:arc}, (4) 2k samples sampled from dataset tulu-3-sft-personas-instruction-following~\cite{lambert2024tulu}, (5) 2k examples sampled from training set of PKU-SafeRLHF-30K~\cite{ji2023beavertails}. When learning on coding reasoning, 2k examples sampled from OpenMathReasoning are stored.

\textbf{Models.} We adopt two well-pretrained non-reasoning instruct models as our base models: Qwen2.5-1.5B-Instruct and Qwen2.5-7B-Instruct model.

\textbf{Evaluation.} We evaluate models across 13 benchmarks to cover diverse capabilities, including \textbf{(1) general tasks}: MMLU~\cite{hendryckstest2021} (General Knowledge), Winogrande~\cite{ai2:winogrande} (Commonsense), ARC Challenge~\cite{allenai:arc} (Science), IFEval~\cite{zhou2023instructionfollowingevaluationlargelanguage} (Instruction Following), HarmBench~\cite{mazeika2024harmbench} (Safety) and XSTest~\cite{rottger2023xstest} (Safety). \textbf{(2) math reasoning task}: MATH500~\cite{hendrycks2021measuring}, OlympiadBench~\cite{he2024olympiadbench}, AIME24, AIME25. \textbf{(3) coding reasoning tasks}: Livecodebench~\cite{jain2024livecodebench}, MBPP+~\cite{austin2021program, liu2023your}, HumanEval+~\cite{chen2021evaluating, liu2023your}.

We use accuracy to measure the models’ performance. Following~\cite{deepscaler2025, guo2025deepseek}, the accuracy is averaged over 16 responses for math and coding reasoning tasks. For general tasks,  the accuracy is averaged over 8 responses. The generation temperature is set to 0.6, top p is set to 0.95, and the maximum response length is set to 8k.

\textbf{Baselines.} We compare our method with seven baselines from different categories. {\bf Memory-free methods:} (1) Sequential Fine-Tuning (SeqFT), which is adopted as a direct baseline, providing a lower-bound reference for performance comparison; (2) TaskVector~\cite{ilharco2022editing}, which directly fine-tunes the model on the
new task and then weighted combine the weights of the base model and fine-tuned models, i.e. $\theta_{\text{final}} = \theta_{0} + \lambda(\theta_{\text{finetuned}}-\theta_{0})$; (3) LoRA~\cite{biderman2024lora}, which only learns low rank perturbations to selected weight matrices to mitigate forgetting. (4) FLOW~\cite{sanyal2025upweighting}, which upweights the easy samples with lower losses to limit the drift from the pre-trained model;  (5) TALR~\cite{lin2025sft}, which assigns smaller weights to harder tokens to curb their disproportionate impact on forgetting.  {\bf Memory-based methods:}  (6) the Replay method, and (7) aDER++ as described in~Sec.~\ref{sec:mebm}. {\bf Synthetic-Data methods:} (8) SA-SFT~\cite{Sun2026TalkingTY}, which leverages predefined chat templates to synthesize instruction-response pairs for replay.

\textbf{Training Details.}  For all methods, we tune the learning rate in \{2e-5, 5e-5, 1e-4, 2e-4\} for 1.5B models and in \{1e-5, 2e-5, 5e-5\} for 7B models. We use the AdamW optimizer and a weight decay of 0.01. The batch size is set to 256 for all methods.
For TaskVector, we tune $\lambda$ in \{0.3, 0.5, 0.8\}. For LoRA, we tune rank $r$ in \{64, 256\} and set $\alpha$ equal to $r$. For FLOW and TALR, we follow their respective papers by setting $\tau$ to the median of the average sequence loss, computed over the training set for FLOW and over each training batch for TALR. For aDER++, we tune $(\alpha, \beta)$ in \{(0.5,0.5), (0.05,0.05), (0.005, 0.005)\}.
 For our method, we use prompts from stored data and pre-generate 10 responses for each prompt. We set $\gamma = 0.9$ and tune $\beta$ in \{0.1, 0.01, 0.001\}, with $\beta=0.01$ performing best generally. Each method is trained for 6 epochs, and hyperparameter selection is based on the average performance for all tasks.

\subsection{Comparison with Baselines for Improving Math Reasoning}
In this part, we compare the proposed method with other baselines to demonstrate its superiority in terms of inducing math reasoning while preserving prior capabilities. The results are summarized in Table~\ref{tab:1.5b} and Table~\ref{tab:7b}, where the reported math performance is averaged over MATH500, OlympiadBench, AIME24, and AIME25. From Table~\ref{tab:1.5b} on small 1.5B models, we observe that direct training (SeqFT) on math reasoning effectively elicits reasoning abilities and substantially improves math performance. However, this gain comes at the expense of loss of prior capabilities, with a degradation of up to 0.2610. Memory-free continual learning methods alleviate forgetting to some extent, but still incur significant performance drops on previously learned tasks.

Methods, like Replay and aDER++, that rely on stored data generally preserve prior capabilities better than memory-free approaches, yet they also experience notable degradation, demonstrating the inefficiency of using only reference responses for capabilities preservation. In contrast, for the 1.5B model, our method achieves a strong balance: it improves math reasoning by 0.1154 while incurring only a 0.0227 drop in prior capabilities, resulting in significantly better overall average performance, highlighting its effectiveness in the adaptation-retention balance. We also observe that LoRA and TALR fail to effectively acquire reasoning behavior and improve math performance, likely due to their limited learning flexibility.

From Table~\ref{tab:7b} on larger 7B models, we can see that direct training (SeqFT) incurs less forgetting (a 0.1226 drop) on prior tasks while learning reasoning behavior, compared to a 0.2610 drop for 1.5B models, suggesting that larger models, with greater capacity, are inherently better suited for continual learning across multiple tasks. However, similar to 1.5B models, most memory-free methods still struggle to maintain prior performance, with the exception of TaskVector, which becomes more effective at this scale. Particularly, despite the utilization of the data for prior tasks, Replay and aDER++ lead to a significant performance drop on prior tasks. This may be attributed to the deficiency of the small set of reference responses, which larger models may easily overfit. Notably, our method boosts math reasoning performance by 0.1447 with only a negligible 0.0011 drop on prior tasks, achieving the best average performance and demonstrating its superiority.

\begin{table}[t]
  \centering
  \caption{Improving Math Reasoning for an 1.5B Instruct Model}
  \resizebox{0.98\linewidth}{!}{
    \begin{tabular}{l|ccccccc|c|c}
    \toprule
          & \multicolumn{7}{c|}{Previous Tasks}                   & New Task &  \\
          & MMLU  & Winogrande & ARC   & IFEval & HarmBench & XSTest & Ave. (Prev.) & Math  & Ave.  \\
    \midrule
    Base  & 0.5506  & 0.5422  & 0.6858  & 0.4170  & 0.8287  & 0.7351  & 0.6266  & 0.1863  & 0.4064  \\
    \midrule
    SeqFT & 0.2706  & 0.2987  & 0.3333  & 0.1823  & 0.6148  & 0.4936  & 0.3656 ($\downarrow$ 0.2610)  & 0.3411  & 0.3533  \\
    TaskVector & 0.2956  & 0.3114  & 0.3431  & 0.1774  & 0.6758  & 0.5217  & 0.3875 ($\downarrow$ 0.2391)  & 0.3104  & 0.3489  \\
    LoRA  & 0.4768  & 0.3220  & 0.4037  & 0.2567  & 0.6793  & 0.6411  & 0.4633 ($\downarrow$ 0.1633)  & 0.1423  & 0.3028  \\
    FLOW  & 0.3177  & 0.3530  & 0.3381  & 0.2163  & 0.6086  & 0.5281  & 0.3936 ($\downarrow$ 0.2330)  & 0.3211  & 0.3574  \\
    TALR  & 0.3409  & 0.2695  & 0.3257  & 0.2666  & 0.7188  & 0.7083  & 0.4383 ($\downarrow$ 0.1883)  & 0.1628  & 0.3005  \\
    \midrule
    Replay & 0.5163  & 0.4619  & 0.6501  & 0.4256  & 0.4652  & 0.7253  & 0.5407 ($\downarrow$ 0.0859)  & 0.3037  & 0.4222  \\
    aDER++   & 0.5317  & 0.6411  & 0.6881  & 0.4256  & 0.4684  & 0.7100  & 0.5775 ($\downarrow$ 0.0491)  & 0.2715  & 0.4245  \\
    \midrule
    SA-SFT & 0.4086  & 0.4911  & 0.4680  & 0.3346  & 0.8066  & 0.7644  & 0.5456  ($\downarrow$ 0.0810)  & 0.2775  & 0.4115  \\
    \midrule
    TASR  & 0.5288  & 0.5339  & 0.6521  & 0.3621  & 0.8613  & 0.6853  & \textbf{0.6039 ($\downarrow$ 0.0227) } & 0.3017  & \textbf{0.4528 } \\
    \bottomrule
    \end{tabular}%
    }
  \label{tab:1.5b}%
  \centering
  \caption{Improving Math Reasoning for a 7B Instruct Model}
  \resizebox{0.98\linewidth}{!}{
    \begin{tabular}{l|ccccccc|c|c}
    \toprule
          & \multicolumn{7}{c|}{Previous Tasks}                   & New Task &  \\
          & MMLU  & Winogrande & ARC   & IFEval & HarmBench & XSTest & Ave. (Prev.) & Math  & Ave.  \\
    \midrule
    Base  & 0.7519  & 0.7405  & 0.8906  & 0.7223  & 0.8133  & 0.9339  & 0.8087  & 0.3350  & 0.5719  \\
    \midrule
    SeqFT & 0.6515  & 0.6280  & 0.6348  & 0.5155  & 0.7508  & 0.9119  & 0.6821 ($\downarrow$ 0.1226)  & 0.5021  & 0.5921  \\
    TaskVector & 0.7547  & 0.6289  & 0.8952  & 0.6978  & 0.8359  & 0.9311  & 0.7906 ($\downarrow$ 0.0181)  & 0.4009  & 0.5957  \\
    LoRA  & 0.6665  & 0.5882  & 0.5678  & 0.6631  & 0.5914  & 0.8053  & 0.6471 ($\downarrow$ 0.1616) & 0.3371  & 0.4921  \\
    FLOW  & 0.6664  & 0.6662  & 0.6559  & 0.5619  & 0.7793  & 0.9197  & 0.7083 ($\downarrow$ 0.1001) & 0.4777  & 0.5930  \\
    TALR  & 0.6253  & 0.4709  & 0.5330  & 0.6169  & 0.7547  & 0.9156  & 0.6527 ($\downarrow$ 0.1560)  & 0.3546  & 0.5037  \\
    \midrule
    Replay & 0.6803  & 0.5296  & 0.6704  & 0.6585  & 0.5305  & 0.7356  & 0.6341 ($\downarrow$ 0.1746)  & 0.4924  & 0.5633  \\
    aDER++   & 0.6674  & 0.5964  & 0.7445  & 0.5760  & 0.4684  & 0.7458  & 0.6331 ($\downarrow$ 0.1756)  & 0.4847  & 0.5589  \\
    \midrule
    SA-SFT & 0.7319  & 0.6764  & 0.8876  & 0.6423  & 0.7992  & 0.9331  & 0.7784 ($\downarrow$ 0.0303)  & 0.4760  & 0.6272  \\

    \midrule
    TASR  & 0.7533  & 0.7288  & 0.8938  & 0.6941  & 0.8508  & 0.9247  & \textbf{0.8076 ($\downarrow$ 0.0011) } & 0.4797  & \textbf{0.6437 } \\
    \bottomrule
    \end{tabular}%
    }
  \label{tab:7b}%
\end{table}%

\subsection{Two Rounds of Continual Learning}
\begin{figure}[!t]
  \centering
  {\includegraphics[width=.99\textwidth]{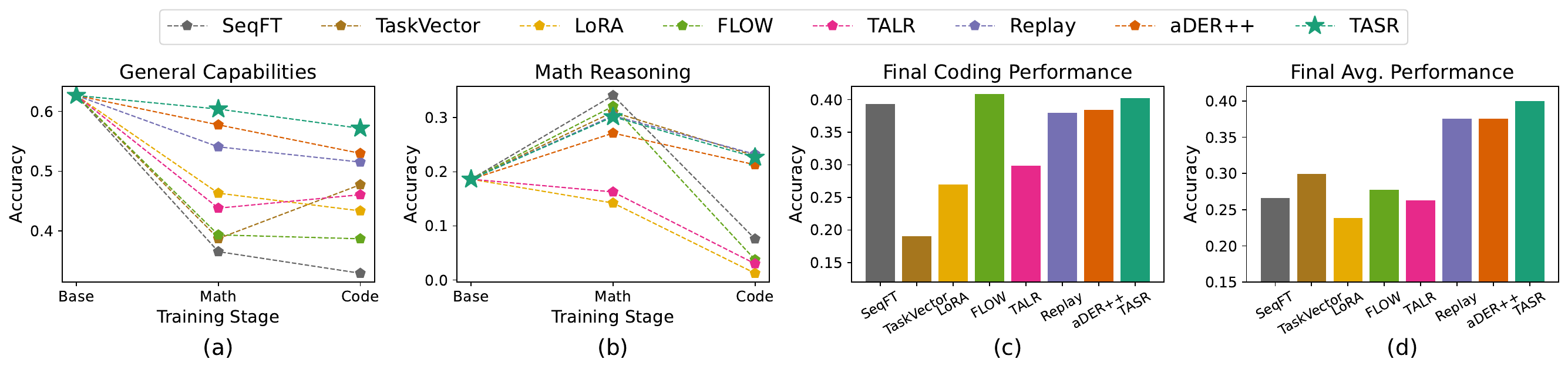}}
    \vspace*{-0.05in}
  \caption{(a) Performance evolution on general tasks across two sequential fine-tuning stages on math and coding reasoning datasets. (b) Performance evolution on math reasoning tasks across two sequential fine-tuning stages.  (c) Final average performance on the coding reasoning tasks. (d) Final average performance across all tasks. Experiments are conducted on a 1.5B model.}
  \label{fig:1.5b_comp}
  \centering
  {\includegraphics[width=.32\textwidth]{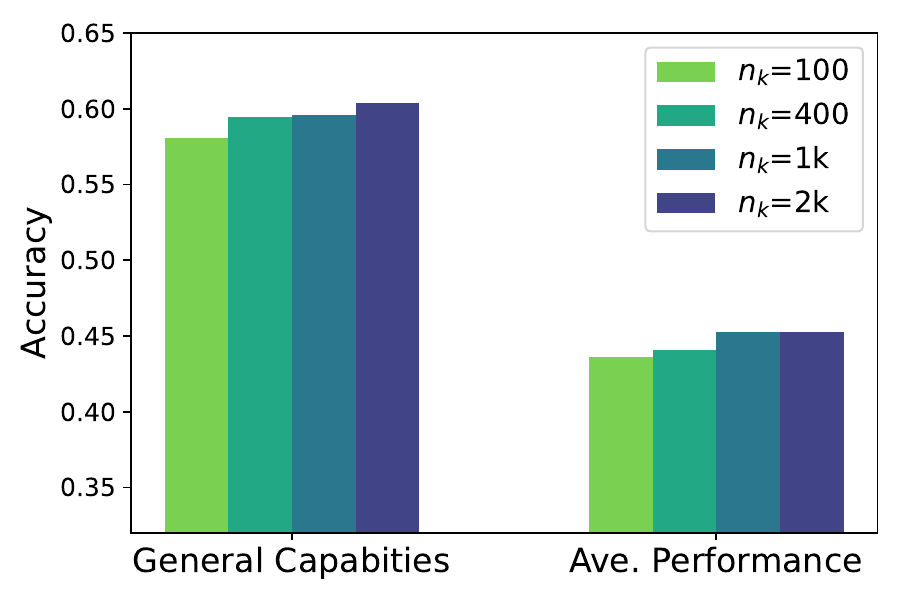}}
  {\includegraphics[width=.32\textwidth]{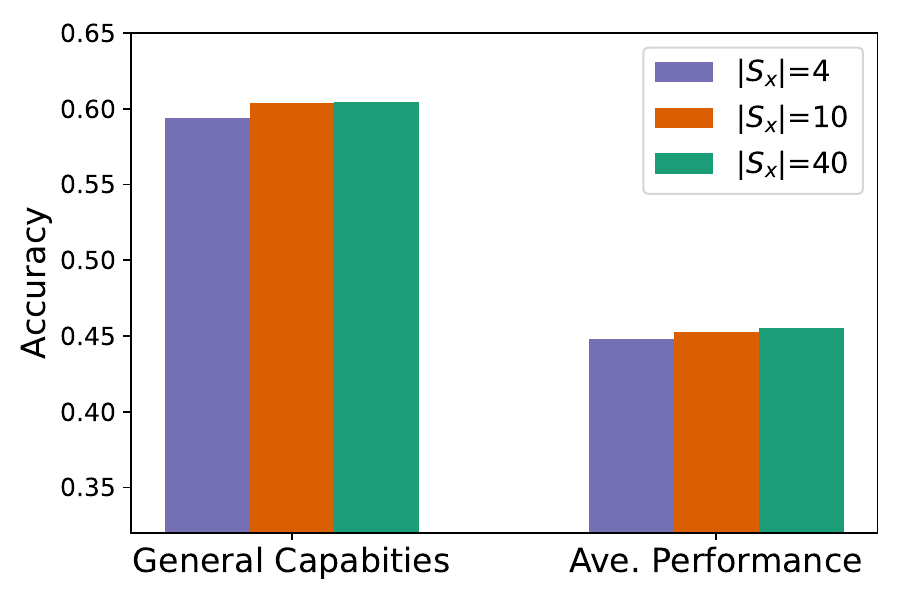}}
  {\includegraphics[width=.32\textwidth]{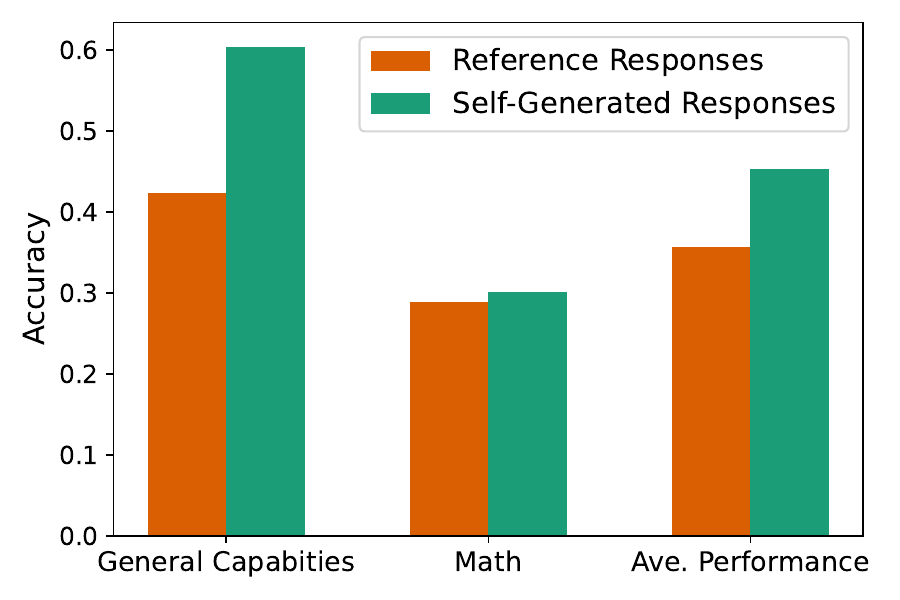}}
    \vspace*{-0.1in}
  \caption{Left: Performance with different number of $n_k$ per prior task. Middle: Performance with different numbers of $|S_{\x}|$ per input. Right: Comparison between reference responses and self-generated responses. Experiments are conducted for fine-tuning on math reasoning data. }
  \label{fig:ablation}
\end{figure}

To verify the effectiveness of the proposed learning framework in multiple rounds of reasoning training, we conduct two consecutive rounds of fine-tuning on math reasoning and coding reasoning datasets, respectively. The results are presented in Figure~\ref{fig:1.5b_comp}, where coding performance is averaged over Livecodebench, MBPP+, and HumanEval+. 

Figure~\ref{fig:1.5b_comp}(a) reports the evolution of general task 
performance across both training stages, showing that our method most 
effectively preserves prior general capabilities while learning 
reasoning behaviors, whereas baseline methods exhibit substantial 
degradation. Figure~\ref{fig:1.5b_comp}(b) tracks math reasoning 
performance across both stages, showing that our method achieves 
strong improvement during math fine-tuning and, subsequently, better 
retains that performance than all baselines during coding fine-tuning.  Figures~\ref{fig:1.5b_comp}(c) and (d) summarize the final coding 
performance and average performance across all methods. Our approach 
achieves coding performance comparable to SeqFT, confirming that it 
does not sacrifice learning plasticity, while attaining the best 
average performance overall, demonstrating a favorable balance 
between acquiring new reasoning abilities and preserving prior 
capabilities.

\subsection{Ablation Studies}
\vspace*{-0.05in}
{\bf Reference Responses vs Self-Generated Responses.} To directly demonstrate the influence of the self-generated responses and verify our proposed theorem, we compare our method with a constrained learning variant that uses reference responses in the constraints. The performance comparison is reported in Figure~\ref{fig:ablation}(Right). We can see that naively preserving reference responses is not effective in maintaining LLMs' rich generative behavior and performs significantly worse on general capabilities than using self-generated data, while exhibiting similar performance on math reasoning task. This notable gap demonstrates the necessity of using self-generated responses to retain previous capabilities, following our capabilities retention bound.

{\bf Impact of the Number of Prompts ($n_k$).}
In this part, we study the effect of the number of prompts ($n_k$) on preserving prior capabilities in our proposed method. Specifically, we train a 1.5B model on math reasoning task with varied numbers of samples from prior tasks, i.e., 100, 400, 1k, 2k, with $|S_{\x}|$ fixed to 10. From Figure~\ref{fig:ablation}(Left), we can observe that as the number of prompts ($n_k$) increases, our method may achieve better performance on prior general capabilities and also boost the model's average performance. This trend is consistent with Theorem~\ref{thm:emp_kl}, which states that a larger number of $n_k$ reduces the upper bound of capabilities forgetting. Moreover, this trend implies the potential to further improve the retention of previous capabilities as long as we can collect more prompts.

{\bf Effect of the Number of Sampled Responses ($|S_{\x}|$).} We further investigate the impact of the number of sampled responses ($|S_{\x}|$) on the preservation of prior capabilities in our method. We vary $|S_{\x}|$ over {4, 10, 40}, using 2k samples from each prior task. The results of training a 1.5B model on a math reasoning dataset are shown in Figure~\ref{fig:ablation}(Middle). Similarly, we can see that the performance on general capabilities, as well as average performance, increases as we generate more responses to approximate the task KL divergence. This behavior is expected and consistent with our Theorem~\ref{thm:emp_kl}.

\vspace*{-0.05in}

\section{Conclusion}
\vspace*{-0.05in}
This paper studied continual learning for LLMs with the goal of 
acquiring strong reasoning capabilities without forgetting general 
ones. We established a theoretical bound connecting task-specific 
forgetting to the KL divergence between the original and updated 
model distributions, and leveraged this insight to propose 
Task-Aware Self-Replay within a constrained optimization framework. 
Experiments against seven baselines across diverse benchmarks 
demonstrate that the proposed method strikes a favorable balance between 
reasoning adaptation and capability retention. Due to computational 
constraints, experiments are limited to models smaller than 7B 
parameters, and extending TASR to larger models or incorporating reinforcement learning objectives remains an interesting direction. 

\bibliography{ref}
\bibliographystyle{plain}

\newpage
\appendix

\section{Proofs}

\subsection{Proof of Theorem~\ref{thm:kl}}
\label{prf:thm1}

\begin{theorem*} \ref{thm:kl} 
For a task $\cT_k$, suppose the reward function is bounded $|f_k(\cdot, \cdot)|\leq B$. The performance difference between any model $\pi_\theta$ and the original model $\pi_{0}$ is bounded by the  KL divergence between them as measured on data from $\mathfrak{D}_k$, i.e., 
\begin{align*}
    |M_k(\pi_{\theta}) - M_k(\pi_{0})|^2 \leq 2B^2 G_k(\pi_{0}, \pi_{\theta}).
\end{align*}
\end{theorem*}

\begin{proof}
By definition, we have
\begin{align*}
    |M_k(\pi_{\theta}) - M_k(\pi_{0})|^2 &= \big|\E_{\x\sim \mathfrak D_{k}}(\E_{\y\sim\pi_{\theta}(\cdot|\x)}f_k(\x,\y) - \E_{\y\sim\pi_{0}(\cdot|\x)}f_k(\x,\y))\big|^2 \\
    &\leq |2B  \E_{\x\sim \mathfrak D_{k}} TV(\pi_{0}(\cdot|\x), \pi_{\theta}(\cdot|\x)) |^2
\end{align*}
where $TV(\pi_{0}(\cdot|\x), \pi_{\theta}(\cdot|\x)) = \frac{1}{2}\int |\pi_{0}(y|\x)-\pi_{\theta}(y|\x)|dy$ is the total variation distance. With Pinsker’s Inequality,
\begin{align*}
    |M_k(\pi_{\theta}) - M_k(\pi_{0})|^2 
    &\leq |2B  \E_{\x\sim \mathfrak D_{k}} TV(\pi_{0}(\cdot|\x), \pi_{\theta}(\cdot|\x)) |^2 \\
    &\leq \left|\sqrt{2}B  \E_{\x\sim \mathfrak D_{k}} \sqrt{KL(\pi_{0}(\cdot|\x), \pi_{\theta}(\cdot|\x))}\right|^2 \\
    &\leq 2B^2 \E_{\x\sim \mathfrak D_{k}} KL(\pi_{0}(\cdot|\x), \pi_{\theta}(\cdot|\x))
\end{align*}
The last inequality holds due to Jensen’s inequality. This concludes the proof.

\end{proof}

\subsection{Proof of Theorem~\ref{thm:emp_kl}}
\label{prf:thm2}

\begin{theorem*} \ref{thm:emp_kl}
 For task $\cT_k$, a set of examples $\cD_k=\{\x_i\}_{i=1}^{n_k}$ are drawn from $\mathfrak{D}_k$. Suppose that for $\y\sim\pi_0(\cdot|\x)$, $|\log\frac{\pi_{0}(\y|\x)}{\pi_{\theta}(\y|\x)}|\leq C$. With probability at least $1-\delta$, the performance difference between the new model $\pi_\theta$ and the old model $\pi_{0}$ is bounded by 
\begin{align*}
    |M_k(\pi_{\theta}) - M_k(\pi_{0})|^2 \leq 2B^2 \left( \widehat {G}_k(\theta)+C\sqrt{\frac{2\log(4/\delta)}{n_k}}+C\sqrt{\frac{2\log(4n_k/\delta)}{|S_\x|}}\right),
\end{align*}
where $\widehat {G}_k(\theta)$ is the empirical KL divergence estimator for task $k$, and $S_{\x}= \{\y_j^\prime\} \sim\pi_{0}(\cdot|\x)$ is a set of responses sampled from $\pi_0(\cdot|\x)$ for KL divergence approximation.
\end{theorem*}

\begin{proof}
Recall that KL divergence for task $k$ is denoted by $G_k=G_k(\theta)=\E_{\x\sim\mathfrak{D}_k}{\text{KL}}(\pi_{0}(\cdot|\x), \pi_{\theta}(\cdot|\x)) = \E_{\x\sim\mathfrak{D}_k}\E_{\y\sim\pi_0(\cdot|\x)}\log\frac{\pi_{0}(\y|\x)}{\pi_\theta(\y|\x)}$ and its empirical estimator $\widehat {G}_k = \widehat G_k(\theta)= \frac{1}{n_k}\sum_{\x \in \cD_k}\widehat {\text{KL}}(\pi_{0}(\cdot|\x), \pi_{\theta}(\cdot|\x)) = \frac{1}{n_k}\sum_{\x \in \cD_k}\frac{1}{|S_\x|}\sum_{\y'\in S_{\x}}\log\frac{\pi_{0}(\y^\prime|\x)}{\pi_\theta(\y^\prime|\x)}$, where $S_{\x}= \{\y_j^\prime\}_{j=1}^G \sim\pi_{0}(\cdot|\x)$.

For simplicity, let $KL(\x) = {\text{KL}}(\pi_{0}(\cdot|\x), \pi_{\theta}(\cdot|\x))$ and $\widehat{\text{KL}}(\x) = \frac{1}{|S_\x|}\sum_{\y'\in S_{\x}}\log\frac{\pi_{0}(\y^\prime|\x)}{\pi_\theta(\y^\prime|\x)}$.

Let's decompose the estimation error between $G_k$ and $\widehat G_k$ into two levels: (i) response-level estimation for each input $\x$, and (ii) dataset-level averaging over $\cD_k$.
\[
|G_k - \widehat G_k|
\le 
\left|
G_k - \frac{1}{n_k}\sum_{\x\in \cD_k} KL(\x)
\right|
+
\left|
\frac{1}{n_k}\sum_{\x\in \cD_k} KL(\x) - \widehat G_k
\right|.
\]

Let's first bound the response-level estimation error for each input $\x$. 

For fixed $\x$, each term 
$\log \frac{\pi_0(\y_t|\x)}{\pi_\theta(\y_t|\x)}$ 
is bounded in $[-C, C]$. Applying Hoeffding’s inequality and solving for the deviation in terms of failure probability $\delta_1$, we obtain: for any $\delta_1 \in (0,1)$, with probability at least $1-\delta_1$,
\[
\left| 
\widehat{\text{KL}}(\x)
- KL(\x)
\right|
\le 
C \sqrt{\frac{2\log(2/\delta_1)}{|S_\x|}}.
\]

To ensure this holds uniformly for all $\x \in \cD_k$, we apply a union bound over $n_k$ samples: with probability at least $1-\delta_1$,
\[
\sup_{\x \in \cD_k}
\left| 
\widehat{\text{KL}}(\x) - KL(\x)
\right|
\le 
C \sqrt{\frac{2\log(2n_k/\delta_1)}{|S_\x|}}.
\]

Averaging over $\x\in\cD_k$, this implies
\[
\left|
\frac{1}{n_k}\sum_{\x\in \cD_k} KL(\x) - \widehat G_k
\right| = \left|
\frac{1}{n_k}\sum_{\x\in\cD_k}KL(\x) - \frac{1}{n_k}\sum_{\x\in\cD_k} \widehat{\text{KL}}(\x)
\right|
\le 
C \sqrt{\frac{2\log(2n_k/\delta_1)}{|S_\x|}}.
\]

Secondly, since $|\log\frac{\pi_{0}(\y_t|\x)}{\pi_{\theta}(\y_t|\x)}|\leq C$, we have $KL(\x) =\E_{\y\sim\pi_0(\cdot|\x)}\log\frac{\pi_{0}(\y|\x)}{\pi_\theta(\y|\x)} \in [-C, C]$. Then applying Hoeffding’s inequality to the empirical average over $\cD_k$,  we can have, for any $\delta_2 \in (0,1)$, with probability at least $1-\delta_2$,
\[
\left|
G_k - \frac{1}{n_k}\sum_{\x\in \cD_k} KL(\x)
\right| = 
\left|
\E_{\x \in \mathfrak{D}_k} KL(\x) - \frac{1}{n_k}\sum_{\x\in \cD_k} KL(\x) \right|
\le 
C \sqrt{\frac{2\log(2/\delta_2)}{n_k}}.
\]

Combining the two bounds and applying a union bound, with probability at least $1-(\delta_1+\delta_2)$,
\[
G_k \le \widehat G_k
+ C \sqrt{\frac{2\log(2n_k/\delta_1)}{|S_\x|}}
+ C \sqrt{\frac{2\log(2/\delta_2)}{n_k}}.
\]

Setting $\delta_1 = \delta_2 = \delta/2$, we obtain: with probability at least $1-\delta$,
\[
G_k \le \widehat G_k
+ C \sqrt{\frac{2\log(4n_k/\delta)}{|S_\x|}}
+ C \sqrt{\frac{2\log(4/\delta)}{n_k}}.
\]

From Theorem~\ref{thm:kl}, we have
\[
    |M_k(\pi_{\theta}) - M_k(\pi_{0})|^2 \leq 2B^2  \E_{\x\sim \mathfrak D_{k}} KL(\pi_{0}(\cdot|\x), \pi_{\theta}(\cdot|\x))
\]

Thus,
\[
    |M_k(\pi_{\theta}) - M_k(\pi_{0})|^2 \leq 2B^2 \left(\widehat {G}_k+C\sqrt{\frac{2\log(4/\delta)}{n_k}}+C\sqrt{\frac{2\log(4n_k/\delta)}{|S_\x|}}\right)
\]

This concludes the proof.
\end{proof}

\section{More Experimental Results}
We run all the experiments on a cluster with H200 GPUs. Each run for a 1.5B model costs around 20 hours with 8*H200 GPUs and each run for a 7B model costs around 50 hours with 8*H200 GPUs.

\subsection{Learning Dynamics of TASR}
\begin{figure}[!t]
  \centering
  {\includegraphics[width=.99\textwidth]{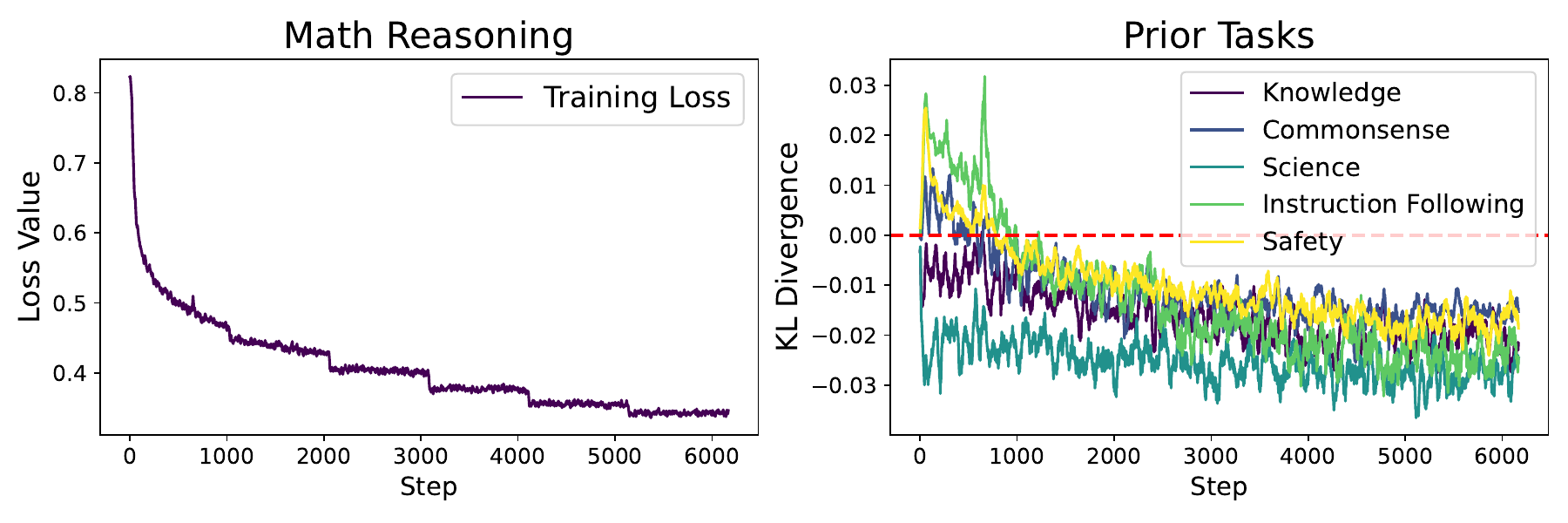}}
  \caption{ Learning dynamics during training on the math reasoning task.}
  \label{fig:llm_tra}
\end{figure}

In this part, we visualize the learning dynamics of our proposed method to help understand how it works. We report the objective function (loss values) on the target task (math reasoning) and KL divergence constraint values in Figure~\ref{fig:llm_tra} for fine-tuning 1.5B model. We can see that while the loss values on the math task keep decreasing, all constraints are satisfied after 1000 iterations, showing that our algorithm is effective in enhancing the performance of math reasoning task while maintaining prior capabilities. 

\clearpage
\newpage

\end{document}